\documentclass[10pt,twocolumn,letterpaper]{article}
\usepackage[T1]{fontenc}
\usepackage[pagenumbers]{cvpr}
\usepackage{graphicx}
\usepackage{amsmath,amssymb,bm}
\usepackage{booktabs,multirow,array}
\usepackage{microtype}
\definecolor{cvprblue}{rgb}{0.21,0.49,0.74}
\usepackage[pagebackref,breaklinks,colorlinks,allcolors=cvprblue]{hyperref}
\hypersetup{pdfauthor={Youlin Li, Hongjie He, Yu Li, Tianlong Liang, Jingyu Zhao, Jonathan Li},pdftitle={ReliableSAM-RS: Learning When and How to Repair Remote Sensing Masks}}

\newcommand{\IoU}{\operatorname{IoU}}

\newcommand{\indicator}{\mathbf{1}}
\newcommand{\papertitle}{ReliableSAM-RS: Learning When and How to Repair Remote Sensing Masks}

\newcommand{\qualfigurewidth}{.86\textwidth}

\renewcommand{\qualfigurewidth}{.78\textwidth}
\makeatletter
\patchcmd{\@maketitle}{\vskip .375in}{\vskip 0pt}{}{}
\patchcmd{\@maketitle}{\vspace*{24pt}}{\vspace*{10pt}}{}{}
\patchcmd{\@maketitle}{\vspace*{12pt}}{\vspace*{0pt}}{}{}
\makeatother
\title{\papertitle}
\author{Youlin Li$^{1,2}$ \quad Hongjie He$^{1,2,3,*}$ \quad Yu Li$^{1,2}$ \quad Tianlong Liang$^{1,2}$\\Jingyu Zhao$^{1,2}$ \quad Jonathan Li$^{1,2,3,*}$\\\parbox{0.95\textwidth}{\centering\small $^{1}$ School of GeoAI and Hinton STAI Institute, East China Normal University, Shanghai 200241, China\\$^{2}$ Key Laboratory of Geographic Information Sciences (Ministry of Education),\\East China Normal University, Shanghai 200241, China\\$^{3}$ Department of Geography and Environmental Management, University of Waterloo, Waterloo, ON, N2L 3G1, Canada\\Corresponding authors: $^{*}$\texttt{hjhe@geoai.ecnu.edu.cn}, $^{*}$\texttt{jli@geoai.ecnu.edu.cn}}}

\begin{document}
\maketitle
\setcounter{dbltopnumber}{3}
\begin{abstract}
Bounding-box prompts enable Segment Anything Models to generate instance masks in remote sensing images, yet these masks often contain incomplete interiors, merged regions, and excess foreground along boundaries. Reliable correction requires both locating spatial errors and deciding whether a proposed edit improves the current mask. We present ReliableSAM-RS, a framework for diagnosis, refinement, and selection built on frozen SAM2.1 with 1.46M trainable parameters. A hierarchical reliability estimator assesses instance-level quality and predicts spatial errors. Guided by this evidence, a directional refiner generates gated additions and removals in mask logits. An action-value selector then compares six candidate masks through predicted gain quantiles and degradation probabilities. Across iSAID, NWPU VHR-10, and two WHU-Mix test sets, ReliableSAM-RS improves mean instance IoU by 3.6\% to 9.7\% relative to SAM2 using identical ground-truth box prompts. With boxes from the DINO and YOLO26m object detectors, refinement increases the cascaded system's mask AP for both detectors on all four evaluation sets. Fixed-candidate experiments show that the learned refiner achieves a larger mean gain than oracle selection among five SAM-only masks. In GT-box ROI evaluations, risk-aware selection reduces degradation rates by more than 50\% compared with unconditional refinement while retaining at least 92.3\% of its mean gain. These results establish diagnosis, directional correction, and candidate-relative selection as complementary components for improving remote sensing instance masks.
\end{abstract}

\begin{figure}[t]
\centering
\setlength{\tabcolsep}{1pt}
\footnotesize
\begin{tabular}{ccc}
GT & SAM2 & Ours \\
\includegraphics[width=.31\linewidth]{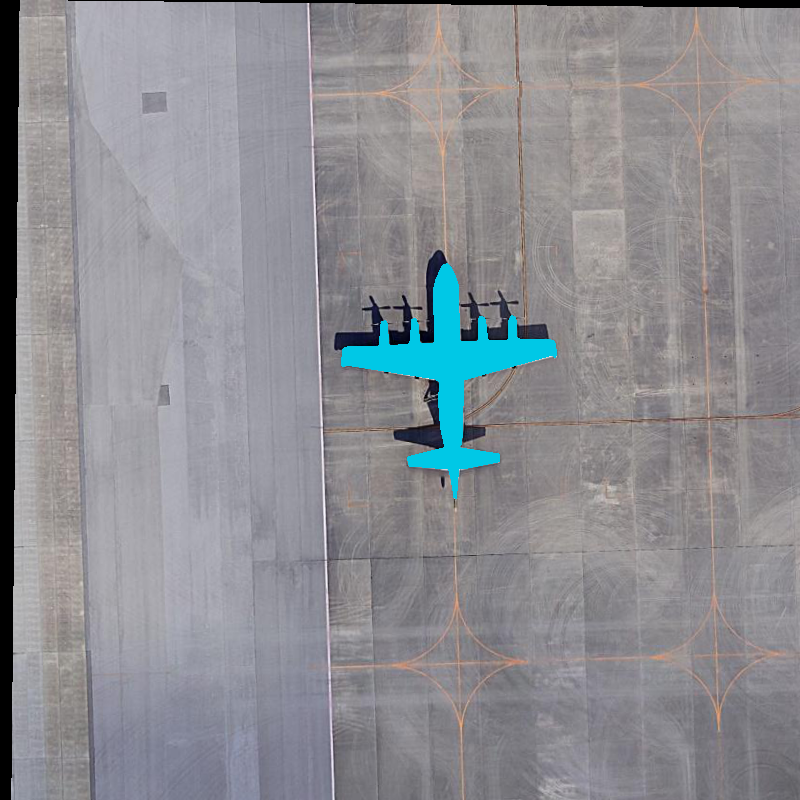} & \includegraphics[width=.31\linewidth]{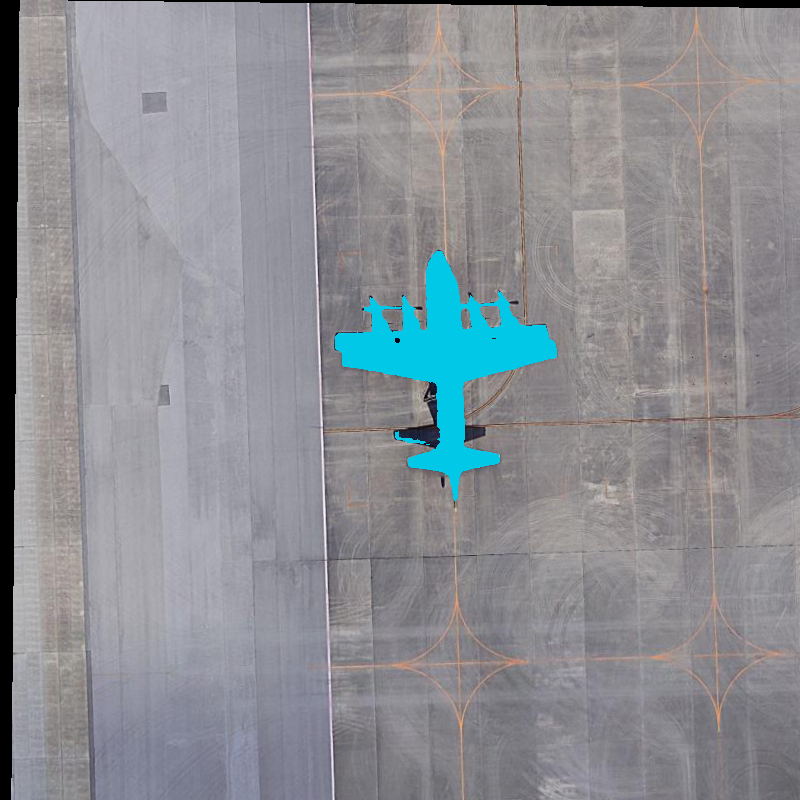} & \includegraphics[width=.31\linewidth]{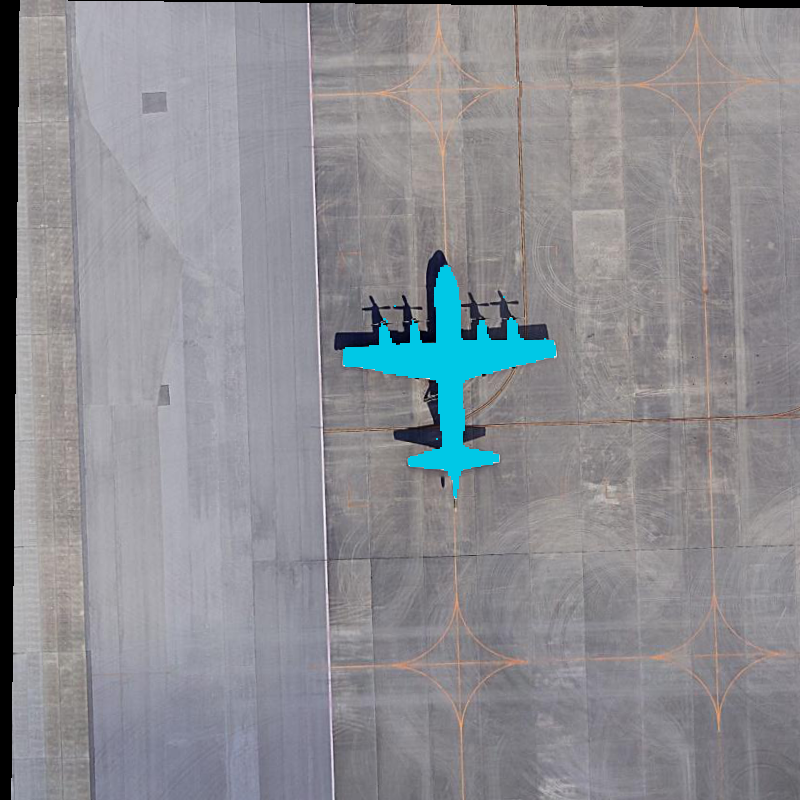} \\
\includegraphics[width=.31\linewidth]{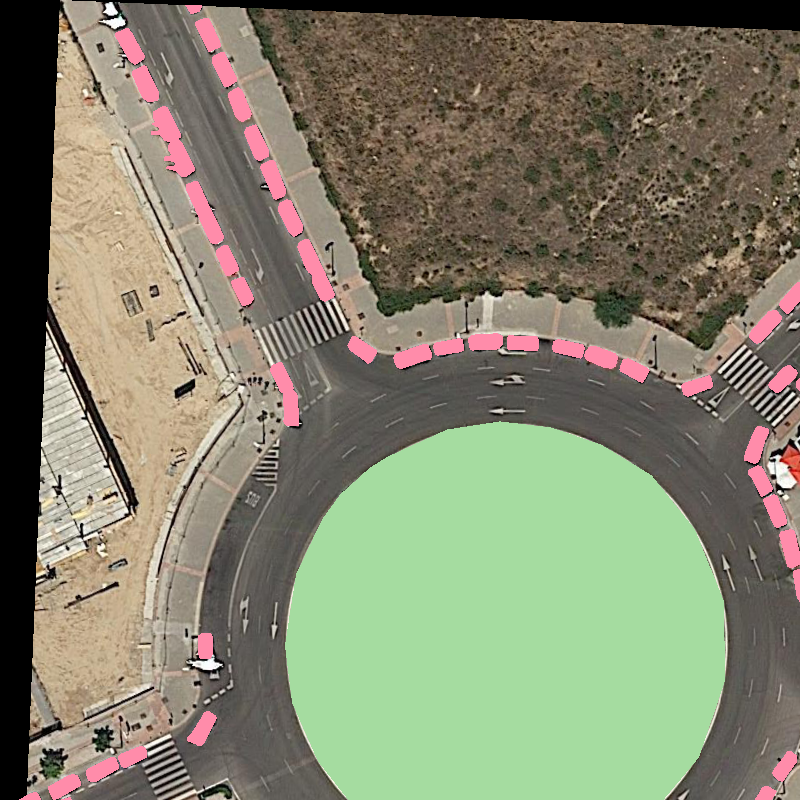} & \includegraphics[width=.31\linewidth]{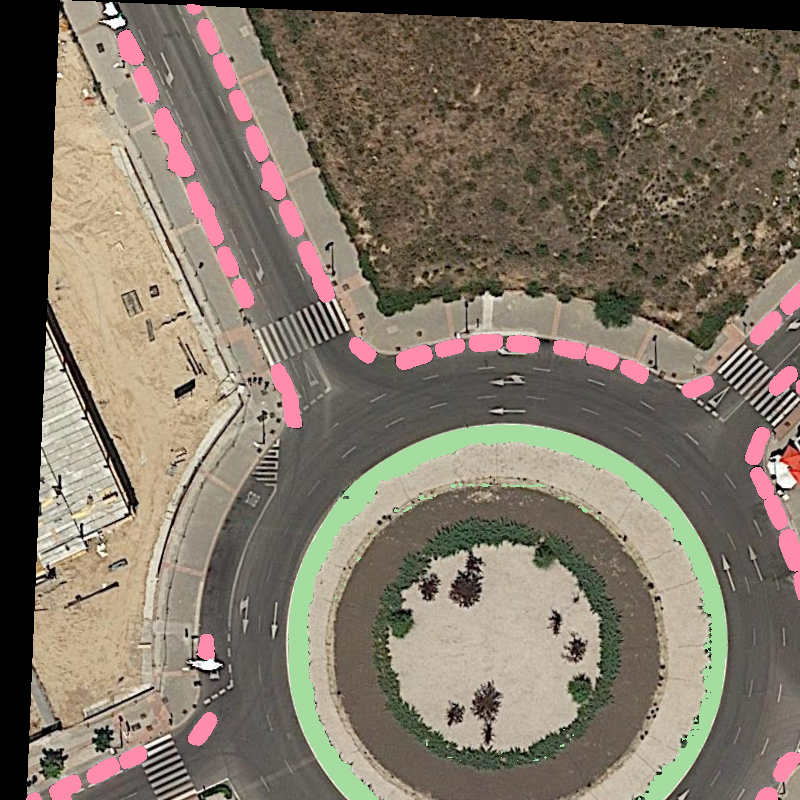} & \includegraphics[width=.31\linewidth]{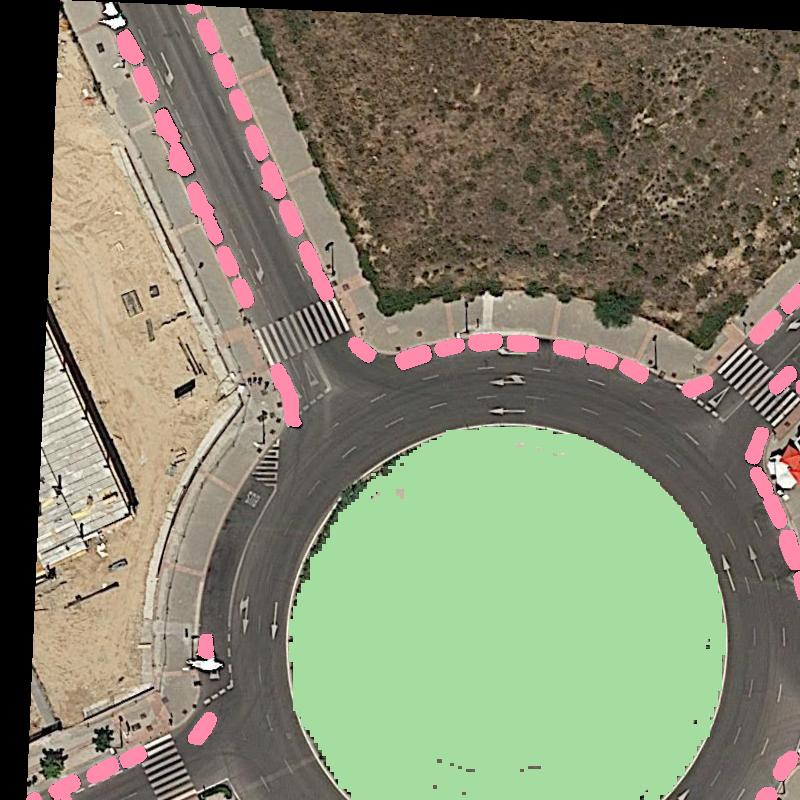} \\
\end{tabular}
\caption{Different errors require different edits. With GT boxes, aircraft contours require removal of excess foreground (top), whereas a roundabout requires completion of its interior (bottom). ReliableSAM-RS diagnoses, refines, and selects for each instance.}
\label{fig:teaser}
\end{figure}

\section{Introduction}\label{sec:intro}
Bounding-box annotations localize objects for prompted segmentation, while precise masks require accurate foreground coverage and boundaries. A segmenter may leave parts of a sports field unsegmented, omit roof sections, or extend beyond an aircraft wing (Fig.~\ref{fig:teaser}). Correction requires recovering missing foreground and removing false positives while preserving correct regions. Large scale variations and dense spatial arrangements make these decisions particularly challenging in aerial imagery~\cite{dota,isaid}. Such errors propagate into automatically generated annotations, making local mask correction a useful complement to advances in object localization and prompted segmentation.

SAM and SAM2 provide general-purpose promptable segmentation~\cite{sam,sam2}, while DINO, a DETR-based object detector, and YOLO supply bounding-box prompts~\cite{dino,yolo26}. SAMRS and RSPrompter extend these capabilities to remote sensing through detection-derived annotations and learned prompts~\cite{samrs,rsp}. SAM-RSIS adapts SAM for detection-assisted segmentation~\cite{samrsis}. HQ-SAM, SAMRefiner, and ReSAM improve decoding, prompting, or refinement~\cite{hq,samrefiner,resam}. These developments motivate an instance-specific decision: which correction should replace an existing mask?

Mask quality describes the current prediction, whereas correction value measures the benefit of a proposed edit. Missing foreground, excess coverage, and incorrect instance boundaries can produce similar quality scores but require different edits. Even a high-quality mask may benefit from local refinement, while an unnecessary change can damage correct regions. Selecting a correction therefore requires connecting the location and direction of an error to the candidate's predicted gain over the current mask.

\begin{figure*}[t]
\centering
\includegraphics[width=\textwidth]{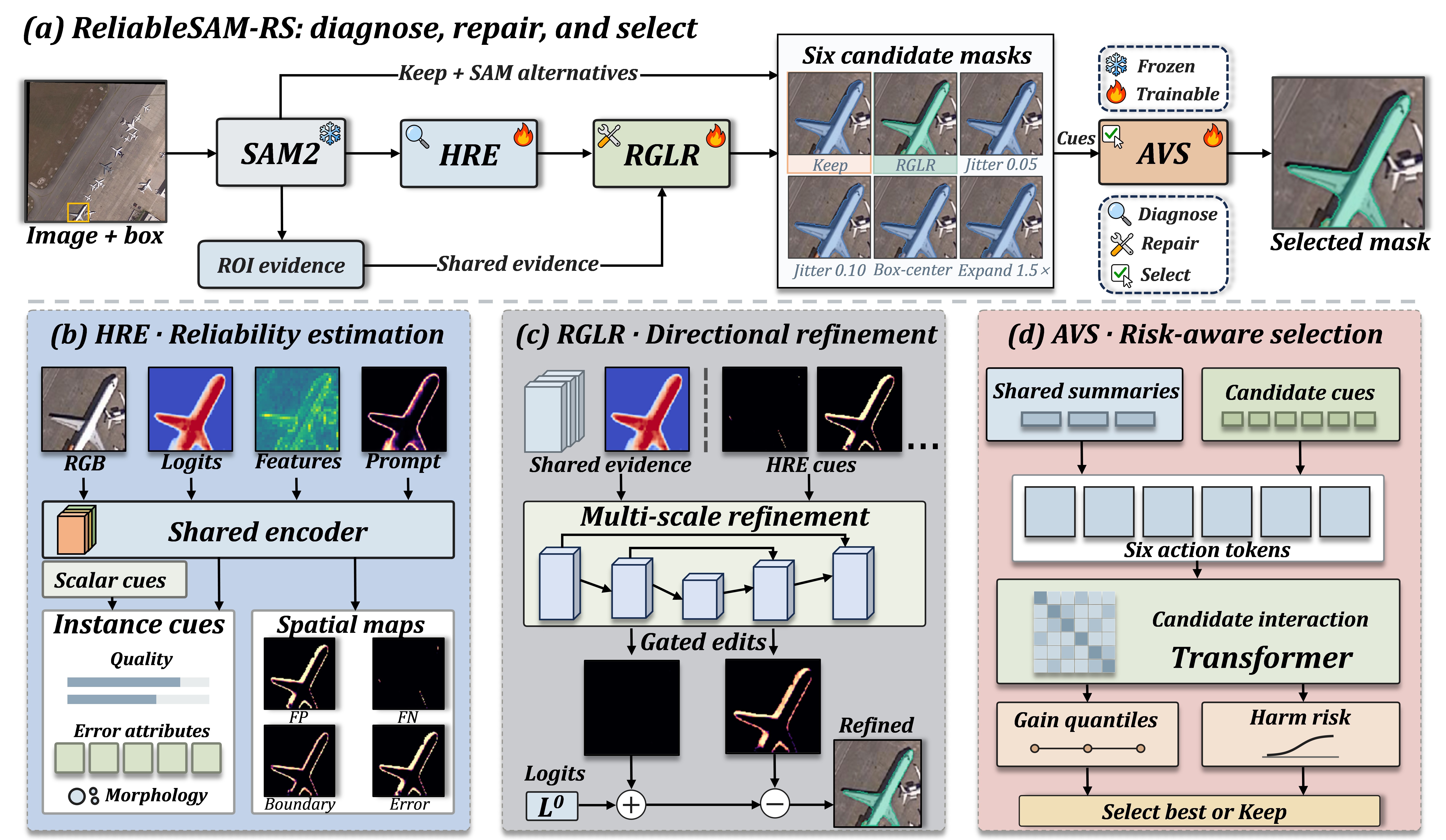}
\caption{\textbf{ReliableSAM-RS architecture.} (a) Frozen SAM2 provides base and alternative masks, together with shared ROI evidence. (b) HRE combines a shared spatial encoder with instance and spatial prediction branches. (c) RGLR uses RGB, SAM features, and base logits (\emph{Shared evidence}) together with predicted error maps and the Fragment probability (\emph{HRE cues}) to produce gated logit additions and removals. (d) AVS combines shared summaries with candidate cues, compares six action tokens, and selects an existing mask.}
\label{fig:framework}
\end{figure*}

ReliableSAM-RS makes this connection through three coordinated modules around frozen SAM2.1 (Fig.~\ref{fig:framework}). The hierarchical reliability estimator (HRE) integrates aligned RGB, SAM features, mask logits, and prompt-consistency evidence to predict instance quality, error-related morphological attributes, and spatial error maps. The reliability-guided local refiner (RGLR) combines the shared evidence with these HRE cues in a multiscale network. Independent gates control positive and negative residuals applied directly to mask logits, correcting missing and excessive foreground within one proposal.

The action-value selector (AVS) compares this proposal with the original mask and four modified-prompt alternatives. Shared summaries describe the instance and its edits, while candidate cues describe each mask's geometry and changes. A candidate-interaction Transformer predicts gain quantiles and degradation probabilities to accept a correction or retain the original. Annotated masks supervise diagnosis, editing, and candidate value. AVS learns from group-wise out-of-fold predictions on held-out image groups.

We evaluate on iSAID, NWPU VHR-10, and WHU-Mix~\cite{isaid,nwpu_instance,whumix}. Within each dataset, one repair model and selection policy serve ground-truth, DINO, and YOLO26m prompts. Refinement improves native-resolution instance overlap and semantic coverage across all four evaluation sets and three prompt sources, including geographically separate WHU-Mix Test II. The modules add 1.46M trainable parameters. Our contributions cover three components.
\begin{itemize}
\item \textbf{Diagnosis.} HRE connects instance quality and morphological error attributes to spatial false-positive, false-negative, boundary-error, and total-error evidence.
\item \textbf{Refinement.} RGLR converts this evidence into independently gated logit additions and removals, producing corrections beyond the tested SAM prompt alternatives.
\item \textbf{Selection.} AVS learns candidate-relative gains and risks from out-of-fold evidence. Fixed-candidate comparisons establish complementary roles for the learned proposal and risk-aware selection. Paired evaluations show gains under ground-truth and detected prompts.
\end{itemize}

\section{Related Work}\label{sec:related}

\paragraph{Prompted segmentation for remote sensing.}
Dense segmentation spans convolutional networks, encoder-decoder architectures, multiscale aggregation, and attention-based prediction~\cite{fcn,unet,psp,fpn,panet,deeplab,maskrcnn,mask2former}. SAM and SAM2 generate masks from spatial prompts~\cite{sam,sam2}, which object detectors can supply automatically~\cite{detr,deformable,dino,yolo26}. SAMRS converts detection annotations into segmentation resources~\cite{samrs}, RSPrompter learns task-specific prompts~\cite{rsp}, and SAM-Adapter adapts representations to challenging scenes~\cite{adapter}. SAM-RSIS progressively adapts SAM's encoder and decoder, integrating detected boxes with learnable mask tokens and high-resolution adapter features~\cite{samrsis}. SAMPolyBuild addresses polygonal buildings~\cite{sampolybuild}. SegEarth-R2 supports semantic, instance, and part-level language-guided segmentation~\cite{segearthr2}. ReSAM iterates through refinement, requerying, and reinforcement under point supervision~\cite{resam}. ReliableSAM-RS learns diagnosis and correction around a frozen segmenter, including an explicit decision about replacing its output.

\paragraph{Mask refinement and quality estimation.}
PointRend selectively predicts uncertain locations, while RefineMask progressively incorporates fine-grained features~\cite{pointrend,refinemask}. HQ-SAM improves decoding through a high-quality token and feature fusion~\cite{hq}. SAMRefiner derives complementary point, box, and mask prompts from coarse predictions to reduce sensitivity to defects in the initial mask~\cite{samrefiner}. ReSAM regenerates prompts during adaptation~\cite{resam}. Mask Scoring R-CNN regresses mask IoU separately from classification confidence~\cite{maskscore}, and Boundary IoU measures contour fidelity alongside region overlap~\cite{boundaryiou}. These quality estimates describe the current prediction. Correction additionally requires the direction and expected benefit of a specific edit. HRE supplies spatial FP/FN and boundary evidence, RGLR constructs directional edits, and AVS estimates their value relative to the original mask. This connects diagnosis to both candidate construction and acceptance.

\paragraph{Reliability and candidate-value selection.}
Calibration relates confidence to empirical correctness~\cite{calibration}. Bayesian uncertainty and ensembles characterize predictive variation~\cite{uncertainty,ensemble}. Selective prediction studies acceptance through trade-offs between risk and coverage~\cite{selective,selectivenet}. Our decision concerns the quality change caused by a candidate for the same instance. Confidence in the original prediction and confidence in a proposed change thus answer different questions. AVS combines quantile gain regression~\cite{quantile}, degradation prediction, and attention-based interactions among candidates~\cite{settransformer,attention}. Instance summaries and candidate descriptors contextualize this comparison, with the original mask providing a zero-gain reference. Group-wise out-of-fold training follows stacked generalization~\cite{stacking}. Held-out upstream predictions furnish evidence for the selector, linking its gain and risk estimates to the diagnoses and corrections encountered in the composed system.

\section{ReliableSAM-RS}\label{sec:method}

\subsection{Overview and shared evidence}\label{sec:evidence}
Given an image $I$ and box prompts $\{b_i\}_{i=1}^{N}$, frozen SAM2.1 Hiera-L~\cite{sam2,hiera} produces an initial mask for each object. ReliableSAM-RS adds three learned modules (Fig.~\ref{fig:framework}(a)). HRE diagnoses mask quality and spatial errors, RGLR proposes a directional correction, and AVS selects among six candidate masks. The original prediction remains available as the Keep action.

For object $i$, a $1.2\times$ expanded box defines its region of interest (ROI). RGB and logit maps are aligned to $128\times128$, and the 32-channel SAM feature tensor is sampled to $32\times32$. Let $L_i^0$ denote the aligned base logits and $M_i^0=\indicator[L_i^0>0]$ their binary mask. These tensors and prompt-consistency maps constitute the \emph{shared evidence}. Predictions from the base box and four alternative prompts yield maps of probability variance, normalized entropy of the mean probability, and absolute disagreement between base and expanded-box predictions. All five reuse one image embedding.

The \emph{scalar cues} summarize confidence, mask/box geometry, prompt agreement, topology, boundary uncertainty, and neighboring-box context. Seventeen measurements and their missingness indicators form a standardized 34-D vector. Spatial evidence describes where a prediction is uncertain, while scalar cues characterize the instance as a whole.

\subsection{Reliability estimation with HRE}\label{sec:hre}
HRE combines a shared spatial encoder with instance-level and spatial prediction branches (Fig.~\ref{fig:framework}(b)). RGB, SAM features, base logits, and prompt-consistency maps each project to 16 channels. Bilinear upsampling aligns the SAM features before concatenation. A fusion convolution and four depthwise residual blocks produce a $64\times128\times128$ feature tensor $F_i$, shared by both branches.

\paragraph{Instance cues.}
Global average pooling of $F_i$, concatenated with the scalar cues, feeds an instance multilayer perceptron (MLP). Its outputs have three roles. \emph{Quality} estimates intersection over union (IoU), boundary F1 (BF1), and the probability of a Good mask. \emph{Error attributes} assign independent probabilities to Good, Boundary, Fragment, Merge, and Global failure, allowing defects to coexist. \emph{Morphology} quantifies excess/missing foreground, the boundary concentration of errors, and discrepancies in component and hole counts. These continuous attributes describe the extent of a defect beyond its categorical presence.

\paragraph{Spatial maps.}
Parallel heads predict false-positive, false-negative, boundary-error, and total-error probabilities, denoted $P_{\mathrm{FP}},P_{\mathrm{FN}},P_B,P_E$. The boundary head additionally receives the base-mask boundary band and $P_E$, relating likely errors to the current contour. Instance cues describe overall reliability, while spatial maps identify locations and correction directions. The four maps and Fragment probability guide RGLR. Instance predictions and spatial statistics also inform AVS. The figure's \emph{Prompt}, \emph{Boundary}, and \emph{Error} labels denote prompt-consistency cues, boundary error, and total error, respectively.

\subsection{Directional refinement with RGLR}\label{sec:rglr}
RGLR combines RGB, SAM features, and $L_i^0$ from the shared evidence with the four spatial maps from HRE (Fig.~\ref{fig:framework}(c)). Its own projection layers feed a three-scale encoder-decoder with skip connections. Features at $128^2$, $64^2$, and $32^2$ combine local contours with object-level context. Upsampling restores the ROI resolution for two-channel proposal and gate heads.

The proposal head predicts nonnegative addition/removal amplitudes $A_\pm\in[0,6]$, and the gate head predicts $G_\pm\in[0,1]$. Let $p_F$ denote HRE's Fragment probability. Directional seeds prioritize missing or excessive foreground and incorporate a boundary-based editing path through
\begin{equation}
\begin{aligned}
s_+&=\max\!\left(P_{\mathrm{FN}},\,0.25P_B(0.5+p_F)\right),\\
s_-&=\max\!\left(P_{\mathrm{FP}},\,0.25P_B\right).
\end{aligned}
\label{eq:seeds}
\end{equation}
The \emph{gated edits} shown in the figure are $D_\pm=s_\pm\odot G_\pm\odot A_\pm$, where $\odot$ denotes elementwise multiplication. They update the same foreground-logit field as
\begin{equation}
L_i^R=L_i^0+D_+-D_-,\qquad M_i^R=\indicator[L_i^R>0].
\label{eq:repair}
\end{equation}
Addition and removal can operate at different locations within one instance. Learned gates regulate edit strength, while HRE evidence provides its spatial direction. The resulting mask enters the candidate bank for instance-specific selection alongside the original prediction.

\subsection{Risk-aware selection with AVS}\label{sec:avs}
The bank contains Keep, RGLR, box jitter at 0.05/0.10, a box with a positive center point, and a box expanded by $1.5\times$. AVS combines two evidence groups (Fig.~\ref{fig:framework}(d)). \emph{Shared summaries} form a 69-D vector $c_i$ containing 35 scalar/area cues, 25 HRE summaries, and nine RGLR edit statistics. HRE summaries include instance predictions and the mean, standard deviation, and maximum of each error map. Edit statistics summarize the gates, effective additions/removals, and changed-pixel fraction. \emph{Candidate cues} form a separate 9-D vector $v_{i,a}$ for each action $a$, encoding mask geometry, changes relative to the base, and SAM score. Each candidate combines the common vector with its own mask descriptors.

Separate projections and learned action embeddings $e_a$ form six 128-D tokens according to
\begin{equation}
z_{i,a}=f_c(c_i)+f_a(v_{i,a})+e_a.
\label{eq:tokens}
\end{equation}
A two-layer, four-head Transformer~\cite{attention} models \emph{candidate interaction}. Its shared prediction head estimates gain quantiles $q_{10},q_{50},q_{90}$ and harm probability $p^{\mathrm{harm}}$. Nonnegative offsets around $q_{50}$ enforce quantile order. Keep has zero gain quantiles and a fixed near-zero harm probability.

AVS scores each action using
\begin{equation}
U_{i,a}=q_{50,i,a}-\beta(q_{50,i,a}-q_{10,i,a})-\gamma p^{\mathrm{harm}}_{i,a}.
\label{eq:utility}
\end{equation}
Median gain rewards correction, the lower-tail gap penalizes uncertainty, and the harm term penalizes degradation. The highest-utility candidate is selected when its utility reaches $\tau$, with Keep retained below this threshold. Calibration fixes $(\beta,\gamma,\tau)$ for aggressive, balanced, and conservative profiles.

Selection retrieves an existing mask. For RGLR, an inverse sampler matched to forward label sampling restores the binary ROI mask to its native crop. The base prediction supplies pixels outside that crop. SAM candidates retain their original image-grid masks. This reconstruction connects local editing to the final image-level output.

\subsection{Learning from out-of-fold evidence}\label{sec:oof}
Training follows the inference sequence. HRE learns diagnosis, RGLR learns from frozen HRE predictions, and AVS learns from the resulting candidate bank. We construct group-wise five-fold out-of-fold (OOF) predictions~\cite{stacking}. Each fold's HRE/RGLR pair is fitted on the other image groups and predicts the held-out group. Internal grouped holdouts select upstream checkpoints. Combining the five held-out prediction sets gives AVS training evidence representative of predictions on unseen images. Final HRE/RGLR models use the complete designated training subset, and separate calibration data determine the selection profiles. Ground-truth masks supply the supervision below, while inference uses image, prompt, and predicted evidence.

\subsection{Loss functions}\label{sec:losses}
\paragraph{HRE supervision.}
For aligned ground-truth mask $G_i$, directional targets are $Y_{\mathrm{FP}}=M_i^0\odot(1-G_i)$ and $Y_{\mathrm{FN}}=(1-M_i^0)\odot G_i$. Their sum gives $Y_E$, and $Y_B=Y_E\odot B_3(G_i)$ restricts errors to a dilated GT boundary band. Quality targets compare the native SAM prediction with its annotation. Let $\ell_{\mathrm{FD}}$ combine focal binary cross-entropy (BCE)~\cite{focal} and Dice. The objective is
\begin{equation}
\mathcal L_H=\mathcal L_{\mathrm{inst}}+
\sum_{t\in\{\mathrm{FP},\mathrm{FN},B,E\}}\ell_{\mathrm{FD}}(P_t,Y_t)
+0.25\mathcal L_{\mathrm{dc}}.
\label{eq:hre_loss}
\end{equation}
The weighted instance objective combines Smooth-L1 quality/morphology regression, IoU ranking, and BCE for Good and error attributes. A consistency term aligns Good predictions with soft quality-derived targets. Directional consistency $\mathcal L_{\mathrm{dc}}$ applies Smooth-L1 between $\min(1,P_{\mathrm{FP}}+P_{\mathrm{FN}})$ and the stop-gradient $P_E$.

\paragraph{RGLR supervision.}
With HRE fixed, we minimize
\begin{equation}
\begin{aligned}
\mathcal L_R={}&\mathcal L_{\mathrm{seg}}+0.75\mathcal L_{\mathrm{pres}}
+1.5\mathcal L_{\mathrm{deg}}\\
&+0.02\mathcal L_{\mathrm{edit}}+0.5\mathcal L_{\mathrm{dir}}.
\end{aligned}
\label{eq:rglr_loss}
\end{equation}
Here $\mathcal L_{\mathrm{seg}}$ combines BCE, Dice, and boundary-weighted BCE with weights 1, 1, and 2. Preservation penalizes $|L_i^R-L_i^0|$ in regions weighted by $1-\max(P_{\mathrm{FP}},P_{\mathrm{FN}},P_B)$. The edit term penalizes the mean of $D_++D_-$, discouraging compensating additions and removals. The degradation surrogate penalizes increases in per-instance BCE-plus-Dice relative to the base, using a 0.002 improvement margin and doubled weight for Good instances. Directional focal/Dice supervision trains the addition proposal against $Y_{\mathrm{FN}}$ and removal against $Y_{\mathrm{FP}}$.

\paragraph{AVS supervision.}
Each candidate has aligned-mask gain $\Delta_{i,a}=\IoU(M_i^a,G_i)-\IoU(M_i^0,G_i)$ and harm label $h_{i,a}=\indicator[\Delta_{i,a}<-0.01]$. The selector minimizes
\begin{equation}
\mathcal L_A=\mathcal L_{\mathrm{quantile}}+0.5\mathcal L_{\mathrm{rank}}
+0.5\mathcal L_{\mathrm{harm}}+0.1\mathcal L_{\mathrm{cal}}.
\label{eq:avs_loss}
\end{equation}
Weighted pinball loss~\cite{quantile} fits the three gain quantiles, emphasizing beneficial and harmful edits. Ranking cross-entropy favors the maximum-gain action using $q_{50}/0.05$ as logits. Weighted BCE learns harm probability, and a squared probability error calibrates it against $h_{i,a}$. These objectives connect spatial diagnosis and foreground reconstruction to the value of accepting a candidate. The supplement provides full supervision details and optimization settings.

\section{Experiments}\label{sec:experiments}

\subsection{Experimental setup}
\paragraph{Datasets and prompts.}
We evaluate on 15-class iSAID~\cite{isaid}, 10-class NWPU VHR-10 instance annotations~\cite{nwpu_instance}, and building-only WHU-Mix Vector~\cite{whumix}, using 50,000, 2,394, and 50,000 refinement-training instances. Evaluation covers 231,019 official iSAID validation instances, 799 NWPU test instances, and 134,134/78,351 WHU Test I/II instances. iSAID uses 800-pixel tiles with 200-pixel overlap and source-image partitions. NWPU/WHU retain native evaluation images and content-group partitions. WHU Test II is geographically separate from training.

GT boxes evaluate repair for annotated objects. DINO~\cite{dino}, the DETR-based object detector, and YOLO26m~\cite{yolo26} provide automatically detected prompts. Detectors share dataset partitions, an 800-pixel reference input, and a 100-epoch ceiling with patience 15, using architecture-specific optimization. This paired evaluation fixes boxes, categories, and scores at detector confidence 0.30.

\paragraph{Training.}
Frozen SAM2.1 Hiera-L is augmented with 0.220M/0.914M/0.327M HRE/RGLR/AVS parameters, totaling 1.46M. The modules are trained with GT-box prompts. The resulting repair weights and frozen balanced policy serve GT, DINO, and YOLO prompts within each dataset. The supplement specifies development/calibration partitions, schedules, and checkpoints.

\paragraph{Metrics.}
\emph{Native instance IoU} averages object-level overlaps. \emph{Native semantic mIoU} pools image-grid confusion counts and averages foreground classes. GT instances are paired by identity. Detector-instance diagnostics use fixed class-aware, confidence-ordered, one-to-one box matches at IoU $\geq0.5$. Semantic mIoU and COCO mask AP~\cite{coco} retain all detections. Semantic maps use score priority and ignore cross-class GT overlaps. WHU mIoU is building IoU.

Selection diagnostics use aligned $128\times128$ ROI IoU, matching action supervision. Harm counts IoU decreases greater than 0.01 at the stated resolution. BF1 uses a two-pixel tolerance. COCO AP uses thresholds from 0.50 to 0.95 in increments of 0.05 and maxDets 900. Box AP uses a score floor of 0.001. Scores are percentages and gains are percentage points (pp), computed before rounding.

\subsection{Repair with ground-truth box prompts}
\begin{table}[!b]
\centering
\caption{GT-box repair at native image resolution (\%). Entries show SAM2 $\rightarrow$ ReliableSAM-RS with the same boxes, categories, and SAM scores.}
\label{tab:gt}
\small
\setlength{\tabcolsep}{2pt}
\begin{tabular*}{\linewidth}{@{\extracolsep{\fill}}lccc@{}}
\toprule
Set & Inst. IoU & mIoU & Mask AP \\
\midrule
iSAID & 63.00 $\rightarrow$ 67.93 & 75.64 $\rightarrow$ 82.34 & 46.35 $\rightarrow$ 55.44 \\
NWPU & 76.92 $\rightarrow$ 84.42 & 73.70 $\rightarrow$ 84.43 & 52.20 $\rightarrow$ 70.48 \\
WHU-I & 80.38 $\rightarrow$ 84.96 & 83.34 $\rightarrow$ 87.62 & 62.02 $\rightarrow$ 70.70 \\
WHU-II & 81.27 $\rightarrow$ 84.17 & 84.28 $\rightarrow$ 86.51 & 64.01 $\rightarrow$ 69.74 \\
\bottomrule
\end{tabular*}
\end{table}

Table~\ref{tab:gt} compares SAM2 and ReliableSAM-RS using the same GT boxes. Native instance IoU increases by 2.90 to 7.50 pp and semantic mIoU by 2.24 to 10.73 pp across all four evaluation sets. NWPU reaches 84.42\% instance IoU and 84.43\% semantic mIoU using 2,394 repair-training instances. WHU-Mix improves on both familiar and geographically separate test regions, showing that the learned corrections transfer across these image distributions.

Native mask AP also improves on every set. On iSAID, AP increases from 46.35\% to 55.44\%, and AP75 rises from 44.35\% to 57.85\%. Native BF1 increases from 85.03\% to 90.05\%. NWPU and WHU-I/II gain 7.97, 9.29, and 6.00 pp, respectively. Higher overlap, boundary agreement, and AP75 show that refinement improves both foreground coverage and instance shape.

\subsection{Repair with detected box prompts}
\begin{table}[t]
\centering
\caption{Detected-box segmentation at confidence 0.30 (\%). Dataset rows give box AP. Segmentation rows show SAM2 $\rightarrow$ ReliableSAM-RS with identical boxes, labels, and scores. AP gains (pp) appear in parentheses. Native instance IoU uses fixed matches. Native mIoU and mask AP retain all detections.}
\label{tab:cascade}
\footnotesize
\setlength{\tabcolsep}{2pt}
\renewcommand{\arraystretch}{1.0}
\begin{tabular*}{\linewidth}{@{\extracolsep{\fill}}lrr@{}}
\toprule
Metric & DINO & YOLO26m \\
\midrule
\textbf{iSAID, box AP} & 46.68 & 48.37 \\
Inst. IoU & 66.24 $\rightarrow$ 69.34 & 67.11 $\rightarrow$ 70.42 \\
mIoU & 54.33 $\rightarrow$ 58.09 & 55.09 $\rightarrow$ 58.12 \\
Mask AP & 28.75 $\rightarrow$ 34.55 (+5.80) & 28.11 $\rightarrow$ 33.50 (+5.39) \\
\midrule
\textbf{NWPU, box AP} & 77.79 & 75.08 \\
Inst. IoU & 76.07 $\rightarrow$ 83.30 & 76.37 $\rightarrow$ 83.48 \\
mIoU & 66.78 $\rightarrow$ 76.17 & 66.46 $\rightarrow$ 75.14 \\
Mask AP & 45.71 $\rightarrow$ 63.73 (+18.02) & 44.65 $\rightarrow$ 61.72 (+17.07) \\
\midrule
\textbf{WHU-I, box AP} & 68.88 & 67.81 \\
Inst. IoU & 79.45 $\rightarrow$ 82.56 & 80.05 $\rightarrow$ 83.18 \\
mIoU & 78.66 $\rightarrow$ 81.45 & 76.28 $\rightarrow$ 79.42 \\
Mask AP & 49.83 $\rightarrow$ 55.70 (+5.86) & 47.82 $\rightarrow$ 53.39 (+5.58) \\
\midrule
\textbf{WHU-II, box AP} & 58.48 & 57.73 \\
Inst. IoU & 79.90 $\rightarrow$ 81.44 & 81.54 $\rightarrow$ 83.03 \\
mIoU & 77.04 $\rightarrow$ 78.20 & 73.37 $\rightarrow$ 74.50 \\
Mask AP & 44.92 $\rightarrow$ 47.47 (+2.55) & 42.67 $\rightarrow$ 44.75 (+2.08) \\
\bottomrule
\end{tabular*}
\end{table}

Table~\ref{tab:cascade} tests two detectors across four evaluation sets. YOLO26m leads DINO in iSAID box AP, whereas DINO leads on NWPU and WHU. ReliableSAM-RS improves native mIoU, mask AP, and matched-instance IoU in all eight combinations. The paired results measure refinement for fixed detected objects.

On iSAID, DINO/YOLO mask AP increases by 5.80/5.39 pp. NWPU gains 18.02/17.07 pp in AP and 22.75/21.48 pp in AP75, reflecting substantial improvement at the stricter overlap threshold. WHU Test I gains 5.86/5.58 pp in mask AP. On geographically separate Test II, AP increases by 2.55/2.08 pp, semantic mIoU by 1.16/1.13 pp, and matched-instance IoU by 1.54/1.49 pp. These gains extend local correction to automatic prompting.

\subsection{Ablations and candidate selection}
\begin{table*}[!t]
\begin{minipage}[t]{0.485\textwidth}
\centering
\captionof{table}{Fixed-candidate selection with GT boxes. Entries give ROI IoU gain (pp) / Harm (\%). GT oracles include Keep with zero Harm.}
\label{tab:selection}
\footnotesize
\setlength{\tabcolsep}{1.5pt}
\renewcommand{\arraystretch}{1.0}
\begin{tabular*}{\linewidth}{@{\extracolsep{\fill}}lcccc@{}}
\toprule
Policy & iSAID & NWPU & WHU-I & WHU-II \\
\midrule
Always RGLR & 5.41/1.75 & 7.20/6.63 & 4.60/3.53 & 2.89/4.88 \\
AVS (bal.) & 5.10/0.63 & 7.62/2.50 & 4.37/1.73 & 2.67/2.37 \\
\midrule
Keep+RGLR oracle & +5.48 & +7.39 & +4.74 & +3.08 \\
SAM-only oracle & +2.72 & +5.60 & +1.88 & +1.42 \\
Full oracle & +5.94 & +8.73 & +5.14 & +3.47 \\
\bottomrule
\end{tabular*}

\end{minipage}\hfill
\begin{minipage}[t]{0.485\textwidth}
\centering
\captionof{table}{Confidence robustness on iSAID. Fixed models and balanced policy yield mask AP and native mIoU gains over SAM2 (pp).}
\label{tab:confidence}
\footnotesize
\setlength{\tabcolsep}{2.2pt}
\renewcommand{\arraystretch}{1.0}
\begin{tabular*}{\linewidth}{@{\extracolsep{\fill}}lcccc@{}}
\toprule
\multirow[c]{2}{*}[-2.6pt]{Conf.} & \multicolumn{2}{c}{DINO} & \multicolumn{2}{c}{YOLO26m} \\
\cmidrule(lr){2-3}\cmidrule(l){4-5}
 & $\Delta$AP & $\Delta$mIoU & $\Delta$AP & $\Delta$mIoU \\
\midrule
0.30 & +5.80 & +3.76 & +5.39 & +3.03 \\
0.35 & +5.68 & +4.04 & +5.36 & +3.09 \\
0.40 & +5.63 & +4.14 & +5.26 & +3.19 \\
0.45 & +5.51 & +4.22 & +5.16 & +3.18 \\
0.50 & +5.36 & +4.19 & +5.04 & +3.08 \\
\bottomrule
\end{tabular*}

\end{minipage}
\end{table*}

\begin{table}[t]
\centering
\caption{RGLR ablations on all 231,019 iSAID validation instances with GT boxes (\%). All refinement rows use unconditional selection and native-grid scoring.}
\label{tab:rglr_ablation}
\footnotesize
\setlength{\tabcolsep}{3pt}
\begin{tabular*}{\linewidth}{@{\extracolsep{\fill}}lrrr@{}}
\toprule
Variant & Inst. IoU $\uparrow$ & Mask AP $\uparrow$ & Harm $\downarrow$ \\
\midrule
SAM2 & 63.00 & 46.35 & 0.00 \\
w/o edit gating & 68.22 & 55.68 & 4.03 \\
w/o HRE feature fusion & 68.60 & 56.18 & 3.36 \\
Complete RGLR & \textbf{68.87} & \textbf{56.32} & 2.92 \\
\bottomrule
\end{tabular*}
\end{table}

\begin{table}[t]
\centering
\caption{Native-grid selection on WHU Test II with fixed detections and six candidates at confidence 0.30. DINO/YOLO use 63,013/54,314 matched instances. Gain is in pp. Harm and acceptance are percentages.}
\label{tab:native_risk}
\footnotesize
\setlength{\tabcolsep}{3pt}
\begin{tabular*}{\linewidth}{@{\extracolsep{\fill}}llrrr@{}}
\toprule
Detector & Policy & $\Delta$IoU $\uparrow$ & Harm $\downarrow$ & Accept \\
\midrule
\multirow{4}{*}{DINO} & Keep & 0.000 & 0.00 & 0.00 \\
 & Always RGLR & +1.643 & 13.13 & 100.00 \\
 & Median only & +1.632 & 13.35 & 99.91 \\
 & AVS (bal.) & +1.543 & 9.86 & 86.83 \\
\midrule
\multirow{4}{*}{YOLO} & Keep & 0.000 & 0.00 & 0.00 \\
 & Always RGLR & +1.567 & 14.13 & 100.00 \\
 & Median only & +1.551 & 14.28 & 99.90 \\
 & AVS (bal.) & +1.492 & 10.21 & 86.04 \\
\bottomrule
\end{tabular*}
\end{table}

\paragraph{Spatial diagnosis.}
On the 5k-instance iSAID development set, HRE's FP/FN maps achieve pooled ROI-pixel F1 of 71.12\%/49.04\% at threshold 0.5 to guide directional editing.

\paragraph{Refiner components.}
Table~\ref{tab:rglr_ablation} evaluates RGLR before AVS. Removing edit gating lowers native instance IoU and mask AP by 0.65/0.64 pp and raises Harm from 2.92\% to 4.03\%. Removing HRE feature fusion yields smaller IoU/AP decreases of 0.27/0.14 pp and raises Harm to 3.36\%. These comparisons support both components, with the larger quality and risk changes associated with gating.

\paragraph{Correction beyond prompt alternatives.}
With fixed candidates (Table~\ref{tab:selection}), Always RGLR exceeds the five-SAM oracle by 2.69/1.60/2.72/1.47 pp in ROI IoU on iSAID, NWPU, and WHU-I/II. Adding SAM alternatives to Keep+RGLR increases oracle gain by 0.40 to 1.34 pp. Learned edits and prompt alternatives thus provide complementary corrections. All oracles include Keep and use GT IoU.

\paragraph{Learning when to accept an edit.}
Across the four GT-box ROI evaluations, balanced AVS more than halves Harm, retains at least 92.3\% of unconditional RGLR's mean gain, and captures 76.93\% to 87.29\% of full-oracle gain. Group-bootstrap 95\% confidence intervals for balanced gains are [4.75, 5.46], [6.13, 9.50], [4.33, 4.41], and [2.64, 2.70] pp. Their positive lower bounds support consistent improvements across the four evaluation sets.

\paragraph{Selection under detected prompts.}
On WHU Test II (Table~\ref{tab:native_risk}), AVS retains 93.9\%/95.2\% of Always RGLR's native IoU gain for DINO/YOLO, with relative Harm reductions of 24.9\%/27.7\%. Median-only selection accepts almost every proposal, yielding Harm of 13.35\%/14.28\%. AVS accepts 86.83\%/86.04\% of edits and lowers Harm to 9.86\%/10.21\%. Together, its candidate scoring and acceptance policy preserve most of the correction benefit while reducing harmful replacements under detected prompts.

\paragraph{Confidence and operating profiles.}
Across confidence thresholds from 0.30 to 0.50 (Table~\ref{tab:confidence}), fixed models and policy retain mask AP gains of 5.36 to 5.80 pp for DINO and 5.04 to 5.39 pp for YOLO. On WHU-I, aggressive/balanced/conservative profiles yield ROI gains of 4.65/4.37/3.69 pp with Harm of 3.60\%/1.73\%/0.73\%. These profiles adjust acceptance preferences using the same trained modules and candidate bank.

\subsection{Object categories, scales, and visual behavior}
\begin{figure}[t]
\centering
\includegraphics[width=\linewidth]{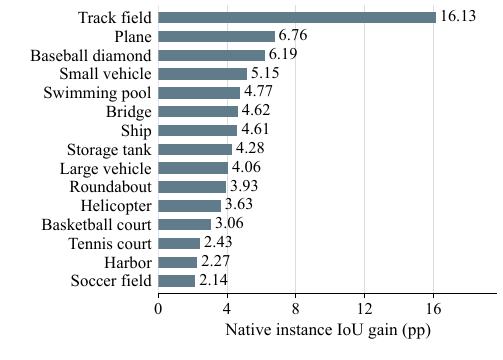}
\caption{GT-box native-instance IoU gains on iSAID (pp). All 15 categories improve, with the largest gain on ground-track fields.}
\label{fig:category_gains}
\end{figure}

\begin{table}[t]
\centering
\caption{GT-box repair across object scales on iSAID. GT foreground area defines small $<32^2$, medium $[32^2,96^2)$, and large $\geq96^2$ pixels.}
\label{tab:scale}
\small
\setlength{\tabcolsep}{3pt}
\begin{tabular*}{\linewidth}{@{\extracolsep{\fill}}lrcc@{}}
\toprule
Scale & Instances & Native inst. IoU (\%) & Gain (pp) \\
\midrule
Small & 206,939 & 60.91 $\rightarrow$ 65.94 & +5.03 \\
Medium & 20,898 & 80.82 $\rightarrow$ 84.72 & +3.90 \\
Large & 3,182 & 82.01 $\rightarrow$ 86.64 & +4.63 \\
\bottomrule
\end{tabular*}
\end{table}

\begin{table}[t]
\centering
\captionof{table}{Published RGB-input segmentation and GT-box-prompted repair (\%). GT rows show SAM2 $\rightarrow$ ReliableSAM-RS with ground-truth boxes and categories.}
\label{tab:literature}
\small
\setlength{\tabcolsep}{3pt}
\renewcommand{\arraystretch}{1.08}
\begin{tabular*}{\linewidth}{@{\extracolsep{\fill}}lr@{}}
\toprule
Method / setting & Score (\%) \\
\midrule
\textbf{iSAID} & \textbf{mIoU} \\
Mask2Former-R50~\cite{mask2former} & 58.82 \\
SegFormer-B5~\cite{segformer} & 65.16 \\
HyperR3SNet-DINOv3~\cite{hyperr3snet} & 67.60 \\
\addlinespace[2pt]
\textit{GT SAM2~\cite{sam2} $\rightarrow$ +RS} & 75.64 $\rightarrow$ 82.34 \\
\midrule
\textbf{NWPU} & \textbf{Mask AP} \\
Mask R-CNN-R50~\cite{maskrcnn} & 59.70 \\
RSPrompter-query~\cite{rsp} & 67.50 \\
RS4D-box~\cite{rs4d} & 60.80 \\
\addlinespace[2pt]
\textit{GT SAM2~\cite{sam2} $\rightarrow$ +RS} & 52.20 $\rightarrow$ 70.48 \\
\midrule
\textbf{WHU-Mix} & \textbf{AP (Test I / II)} \\
P2PFormer-R50~\cite{p2pformer} & 60.60 / 50.70 \\
GCP-R50~\cite{gcp} & 62.00 / 52.90 \\
\addlinespace[2pt]
\textit{GT, I SAM2~\cite{sam2} $\rightarrow$ +RS} & 62.02 $\rightarrow$ 70.70 \\
\textit{GT, II SAM2~\cite{sam2} $\rightarrow$ +RS} & 64.01 $\rightarrow$ 69.74 \\
\bottomrule
\end{tabular*}
\par\vspace{3pt}
\begin{minipage}{\linewidth}\footnotesize
Literature scores follow the protocols reported in HyperR3SNet~\cite{hyperr3snet}, RS4D~\cite{rs4d}, and GCP~\cite{gcp}, respectively. WHU references evaluate polygons. +RS denotes our balanced repair.
\end{minipage}

\end{table}
Figure~\ref{fig:category_gains} shows positive native-instance IoU gains for all 15 iSAID categories. Ground-track fields gain 16.13 pp, aircraft 6.76 pp, and baseball diamonds 6.19 pp, consistent with the different interior and boundary errors shown in the qualitative comparisons. Table~\ref{tab:scale} further shows improvement in every size group. Small objects account for 89.58\% of the evaluated instances and contribute 4.51 pp of the overall 4.93-pp instance-IoU improvement. Medium and large objects also gain 3.90 and 4.63 pp, demonstrating that improvement is present beyond the dominant small-object population.

\paragraph{Published segmentation systems.}
Table~\ref{tab:literature} presents published semantic, instance, and polygonal segmentation systems alongside GT-prompted repair. HyperR3SNet, RS4D, and GCP advance representation adaptation, efficient prediction, and geometric regularization, respectively. The RGB-input methods provide context for remote sensing segmentation, while our paired GT rows quantify the improvement obtained with fixed object locations and categories.

\begin{figure*}[t]
\centering
\includegraphics[width=\qualfigurewidth]{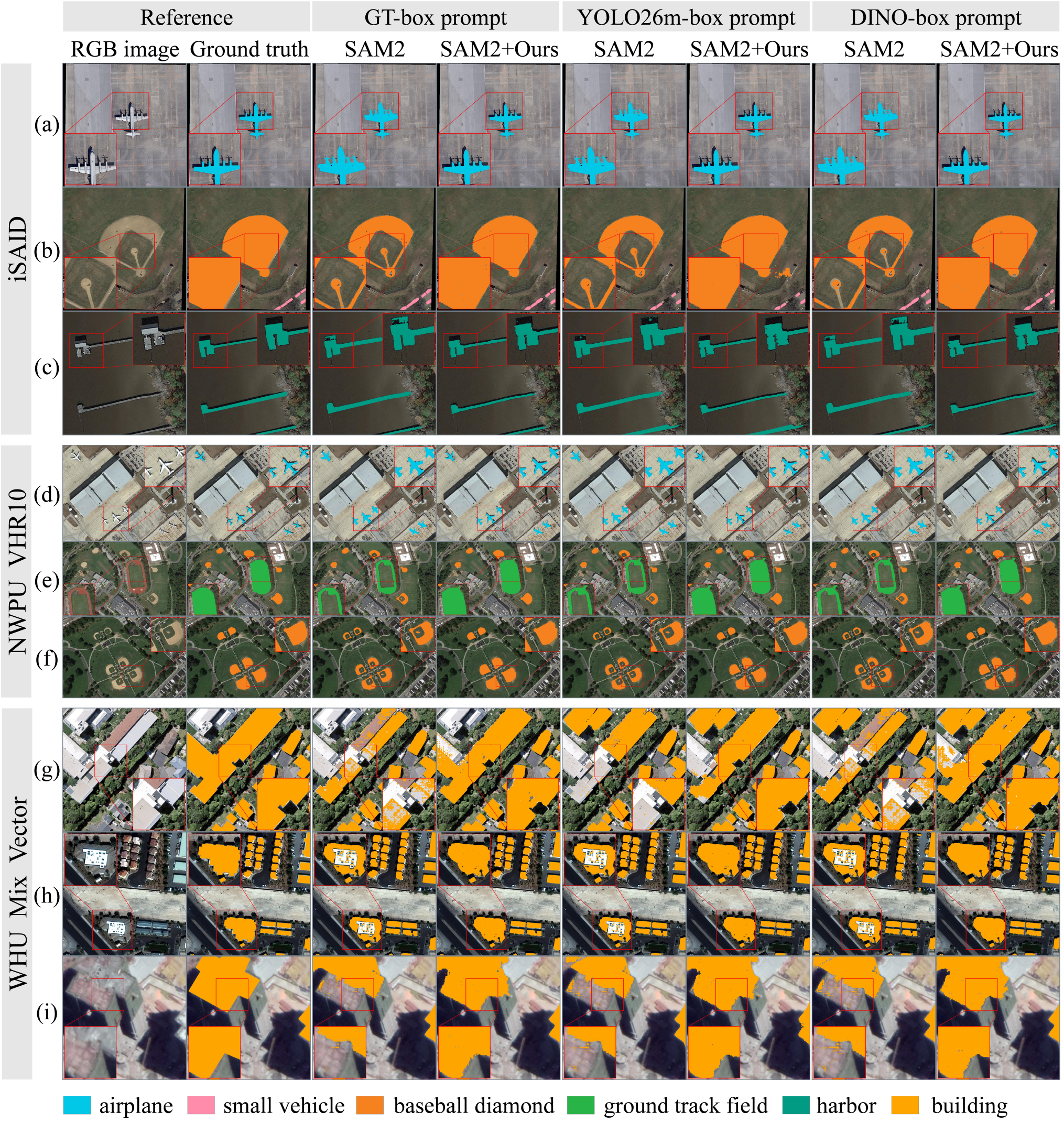}
\caption{\textbf{Paired refinement with magnified details.} Three images each from iSAID (a to c), NWPU VHR-10 (d to f), and WHU-Mix Test I (g to i). Columns show RGB, GT, and SAM2 before/after repair with GT, YOLO26m, and DINO prompts. Red boxes and connected insets expose local changes, with colors identifying categories.}
\label{fig:qualitative}
\end{figure*}

\paragraph{Paired visual comparisons.}
Figure~\ref{fig:qualitative} presents three images per dataset with red magnified insets. On iSAID, refinement trims excessive aircraft foreground, fills a baseball-diamond interior, and narrows harbor structures toward their annotated extent. NWPU similarly shows aircraft-contour correction and completion of track-field and baseball-diamond interiors. WHU-Mix highlights recovery of missing roof coverage and adjustment of building margins. The GT, YOLO, and DINO pairs show how these operations act on masks initialized by different box sources. The insets expose local foreground additions and removals in context. These changes complement the BF1 and AP75 gains by showing where additional overlap is obtained. Interior recovery and boundary trimming across prompt sources connect aggregate gains to local corrections on the native image grid.

\section{Conclusion}
ReliableSAM-RS learns to diagnose, repair, and select instance masks around frozen SAM2. HRE localizes errors and estimates quality. RGLR converts reliability evidence into gated foreground additions and removals, and AVS compares gains and degradation risks before replacing the original mask. Across three remote sensing datasets, the 1.46M-parameter system improves native instance overlap, semantic coverage, and mask AP under GT and detector prompts. Fixed-candidate comparisons show that learned edits expand the correction available from SAM prompting, while risk-aware selection reduces harmful replacements and preserves most of the gain. On the full iSAID validation set, component ablations support gating and HRE fusion for improving native mask quality and reducing degradation under the same GT prompts.

\label{page:mainend}
\clearpage
\section*{LLM Usage Statement}
OpenAI Codex assisted with selected code edits, document organization, and manuscript polishing. The authors take responsibility for all scientific claims, implementation, final results, and submission.\par
{\small
\bibliographystyle{ieeenat_fullname}
\bibliography{references}
}

\end{document}